\documentclass[a4paper,fleqn]{cas-dc}

\usepackage[numbers]{natbib}
\usepackage[table]{xcolor}
\usepackage{multirow}
\usepackage{makecell}
\usepackage{enumitem}
\usepackage{diagbox}
\usepackage{threeparttable}
\def\tsc#1{\csdef{#1}{\textsc{\lowercase{#1}}\xspace}}
\tsc{WGM}
\tsc{QE}
\tsc{EP}
\tsc{PMS}
\tsc{BEC}
\tsc{DE}

\begin{document}
\let\WriteBookmarks\relax
\def\floatpagepagefraction{1}
\def\textpagefraction{.001}

\shorttitle{Hierarchical Embedding Alignment for Brain Decoding}
\shortauthors{Gao et~al.}

\title [mode = title]{Rewiring Brain-to-Vision Mapping: Hierarchical Embedding Alignment for Brain Decoding}

\author[1]{Xiang Gao}
\credit{Conceptualization, Methodology, Software, Formal analysis, Investigation, Writing -- original draft, Visualization}

\author[1]{Hui Tian}[orcid=0000-0002-7952-571X]
\cortext[cor1]{Corresponding author}
\cormark[1]
\ead{hui.tian@griffith.edu.au}
\credit{Validation, Supervision, Conceptualization}

\author[1]{Yanming Zhu}
\credit{Supervision, Conceptualization, Visualization, Methodology, Writing -- review \& editing}

\author[1]{Xuefei Yin}
\credit{Supervision, Conceptualization, Methodology, Writing -- review \& editing}

\author[1]{Alan Wee-Chung Liew}
\credit{Supervision, Conceptualization, Methodology}

\affiliation[1]{organization={School of Information and Communication Technology, Griffith University},
                addressline={Parklands Drive},
                city={Southport},
                postcode={4222},
                state={QLD},
                country={Australia}}

\begin{abstract}
EEG-based visual decoding aims to identify visual stimuli from neural activity and provides a computational tool for investigating brain-to-vision correspondence. Existing methods commonly align EEG signals with visual representations in a single embedding space, overlooking the hierarchical organization of visual processing and temporal dynamics of neural responses. To address these limitations, we propose a hierarchical EEG-visual embedding alignment paradigm that captures early-stage, late-stage, and category-level correspondences between neural signals and visual features. To incorporate the temporal characteristics of visual-evoked responses, we introduce an ERP-guided temporal prior weighting module that emphasizes distinct post-stimulus windows for low-level and high-level representation learning. We further develop a dual-graph spatiotemporal encoder to model electrode-topology dependencies and temporal continuity. Extensive experiments on benchmark datasets under intra-subject and inter-subject zero-shot settings demonstrate that our method outperforms state-of-the-art approaches. This work offers a new perspective on brain decoding through hierarchical embedding alignment between neural activity and visual stimuli.
\end{abstract}


\maketitle

\section{Introduction}
\label{sec:introduction}



Visual brain decoding seeks to interpret neural activity and recognize visual stimuli perceived by the brain \cite{haynes2009decoding}. With millisecond-level temporal resolution, electroencephalography (EEG) provides a non-invasive window into the dynamic formation of visual representations in the human brain. EEG-based visual decoding offers a computational framework for investigating the progressive representation of visual information in neural dynamics \cite{cichy2014resolving,carlson2013representational}. Since human visual perception involves the transformation of sensory inputs into increasingly abstract perceptual and semantic representations, effective EEG decoding requires models that can capture the structured relationship between time-varying neural responses and multi-level visual representations.
Recent studies have achieved notable progress by using deep learning to map EEG signals to visual representations \cite{zeng2023dm,ferrante2024decoding,ma2024cognition,zhang2025category}. These methods have improved visual decoding performance through neural representation learning, cross-modal alignment, and visual-semantic supervision. Nevertheless, EEG-based visual decoding remains highly challenging because EEG signals are noisy, spatially distributed, temporally dynamic, and closely related to the hierarchical organization of visual processing. Existing methods still struggle to sufficiently model such complex neural-visual relationships, which limits decoding accuracy, robustness, and generalization \cite{li2024visual,wu2025bridging}.


\begin{figure}
\centering
\includegraphics[width=0.95\linewidth]{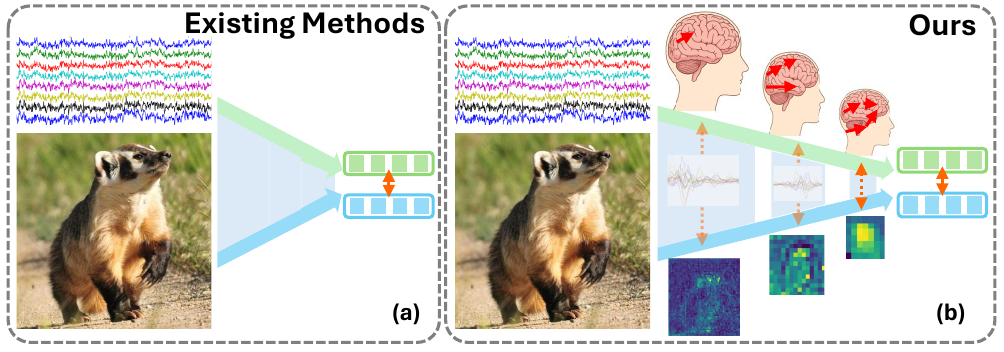} 
\caption{Motivation: (a) existing paradigm relies on only global alignment; (b) our stage-wise paradigm establishes multi-level embedding alignment.
It is grounded in neuroscientific evidence on the staged flow of visual information in the human cortex and enables the model to learn in a progressive manner across event-related potential windows.}
\label{fig0:head}
\end{figure}

A key limitation of existing methods is their reliance on global correspondences between brain signals and visual content, while ignoring the hierarchical nature of visual processing in the human brain \cite{chen2024visual,zhang2025cognitioncapturer,ferrante2024decoding}. Neuroscience studies suggest that visual perception proceeds through multiple cortical stages, where low-level perceptual cues are progressively transformed into higher-level semantic representations through the ventral and dorsal streams and distributed cortical pathways \cite{felleman1991distributed,goodale1992separate}. However, most current approaches directly align an integrated EEG representation with visual embeddings, without explicitly preserving such stage-specific neural-visual correspondences. This global alignment paradigm may compress heterogeneous perceptual and semantic information into a single embedding space, thereby weakening the expressive capacity of EEG representations and limiting decoding performance.

Another gap lies in inadequate modelling of temporal dynamics in neural responses \cite{akyurek2025temporal,sugimoto2024image}. Visual-evoked EEG responses are not temporally homogeneous; instead, they evolve from early sensory processing to later perceptual and semantic stages. Neuroscientific studies have shown that different post-stimulus time windows are associated with distinct cognitive functions during visual perception \cite{kappenman2021erp,xu2021review,singh2024learning,graumann2022spatiotemporal,proverbio2007emergence}. However, most existing methods encode or aggregate the entire EEG epoch into a unified representation, without explicitly distinguishing the functional roles of different temporal segments. Such temporal compression may weaken stage-specific neural evidence and obscure the correspondence between evolving EEG responses and multi-level visual representations.

Moreover, EEG signals are inherently structured as spatially distributed multivariate time series. Electrode channels are not independent observations, but are organized according to scalp topology and reflect coordinated neural responses across brain regions. Although recent multimodal methods enhance EEG representations with visual or textual information \cite{du2023decoding,zhang2025cognitioncapturer}, they often emphasize cross-modal fusion while insufficiently modeling the intrinsic spatial-temporal organization of EEG itself. In particular, inter-channel dependencies, temporal continuity, and their coupled interactions are rarely exploited in a unified manner. Consequently, the learned EEG representations may fail to preserve coordinated neural activity across electrodes and its temporal evolution, leading to suboptimal neural-visual alignment.


To address the above challenges, we propose a brain-inspired framework for EEG-based visual decoding that models neural-visual representation learning in a stage-aware manner. Instead of relying on a single global EEG embedding, the proposed framework establishes hierarchical correspondences between EEG features and multi-level visual features, allowing low-level perceptual cues and high-level semantic information to be aligned at different abstraction levels. To further characterize the temporal evolution of visual perception, we introduce an event-related potential (ERP)-guided temporal attention-distinguishing mechanism, which emphasizes EEG segments associated with different perceptual or semantic stages and incorporates temporal neural evidence into the hierarchical alignment process. In addition, we design a dual graph network to exploit the intrinsic spatial-temporal organization of EEG signals, where the spatial graph models topology-dependent interactions among electrodes and the temporal graph captures the continuity of neural responses across successive time segments. Extensive experiments on benchmark datasets demonstrate the effectiveness of the proposed framework under both intra-subject and inter-subject settings. We further evaluate the model on THINGS-MEG to examine its generalization across neural recording modalities. Additional analyses, including ablation studies, the effect of neighborhood size $K$ in sCNet, model complexity comparison, and temporal sensitivity discussion, further support the robustness and effectiveness of the proposed hierarchical spatial-temporal decoding strategy.

The main contributions are summarized as follows:
\begin{itemize}[itemsep=0pt, topsep=0pt]
    \item Unlike existing methods that rely on a global alignment, we propose a new stage-wise brain decoding framework inspired by the hierarchical visual processing mechanism of the human brain. This framework achieves brain-like staged decoding through multi-level embedding alignment between neural and visual features.
    \item We introduce an ERP-based temporal-distinguishing attention to model stage-dependent shifts in neural attention during perceptual processing, enabling the decoder to capture the progressive formation of visual perception.
    \item We design a dual graph network that leverages 3D spatial topology and temporal dependencies to model the structured spatiotemporal relationships in EEG signals, resulting in more expressive neural representations.
    \item Extensive experiments on benchmark datasets demonstrate state-of-the-art performance, offering a neuroscientifically grounded perspective on brain decoding through hierarchical modeling. 
\end{itemize}

\section{Related Work}

\subsection{EEG-based Visual Decoding and Embedding Alignment}
EEG-based visual decoding has been widely studied through the lens of representation translation, where neural signals are encoded into a latent space that can be compared with visual or semantic features. Rather than treating EEG decoding as conventional classification, this line of work usually relies on pretrained visual or vision-language models to provide structured target spaces for neural representation learning. Ferrante \textit{et al.} \citep{ferrante2024decoding} distill EEG features into a CLIP-based embedding space, enabling image retrieval from brain activity. Du \textit{et al.} \citep{du2023decoding} introduce a multimodal graph framework to connect neural, visual, and linguistic information, while Song \textit{et al.} \citep{song2024decoding} employ self-supervised contrastive learning to improve the transferability of EEG representations.
To improve the reliability of such neural-to-visual translation, recent studies have introduced different forms of auxiliary constraints. Wu \textit{et al.} \citep{wu2025bridging} use an uncertainty-aware blur prior to reduce the ambiguity caused by noisy EEG responses. Zhang \textit{et al.} \citep{zhang2025cognitioncapturer} incorporate visual priors such as texture and depth to enrich the supervision space, whereas Zhang \textit{et al.} \citep{zhang2025category} combine wavelet-domain modeling with category-aware contrastive learning to strengthen semantic discrimination. Chen \textit{et al.} \citep{chen2024visual} introduce semantic consistency regularization for EEG-visual matching, and Shi \textit{et al.} \citep{shi2025brainalign} exploit frequency-aware temporal information to improve the separability of EEG embeddings.

\subsection{Hierarchical Visual Processing and Multi-level Alignment}

Visual perception has been widely understood as a hierarchical process that progressively transforms sensory inputs into increasingly abstract perceptual and semantic representations. Neuroscientific studies have shown that the visual cortex is organized through distributed hierarchical pathways, with ventral and dorsal streams supporting complementary aspects of visual processing \citep{felleman1991distributed,goodale1992separate}. Computational neuroscience studies further suggest that hierarchical visual models can explain important properties of neural representations, and that human object recognition unfolds through temporally and representationally distinct stages \citep{yamins2016using,cichy2014resolving,cichy2016comparison}.
These findings motivate multi-level neural-visual alignment in EEG decoding. However, most existing EEG-based visual decoding methods still align EEG features with a single integrated visual embedding, which may obscure stage-specific correspondences between neural activity and visual representations. Different from such global alignment strategies, our method explicitly associates EEG features with visual representations at different abstraction levels, thereby preserving the hierarchical structure of visual perception in EEG representation learning.

\subsection{ERP-aware Temporal Dynamics in EEG Decoding}
EEG signals provide high temporal resolution and capture the dynamic evolution of neural responses during visual perception. Neuroscience studies show that different EEG time windows are associated with distinct perceptual and cognitive processes, with early responses reflecting low-level sensory processing and later responses gradually involving object recognition and category-level cognition \cite{kappenman2021erp, graumann2022spatiotemporal, xu2021review}. This suggests that EEG temporal modeling should move beyond generic sequence aggregation and explicitly distinguish stage-dependent neural representations.
Existing EEG-based visual decoding methods have attempted to model temporal information through temporal aggregation, convolutional encoders, recurrent networks, or attention mechanisms \cite{song2024decoding, ma2024cognition, chen2024visual}. However, most of them learn temporal representations implicitly, without clearly distinguishing the functional roles of different ERP-related time windows. As a result, stage-specific neural patterns related to early perceptual processing and later visual recognition may be mixed into a single global temporal representation. Although Xiao \textit{et al.} \cite{xiao2025eeg} address EEG nonstationarity, their method mainly focuses on signal-level temporal variation rather than ERP-guided stage-specific visual cognition. To overcome this limitation, we introduce an ERP-based temporal attention-distinguishing mechanism to model stage-dependent temporal emphasis, enabling progressive EEG-to-visual decoding.


\subsection{Spatiotemporal Structure Modeling}

EEG signals are recorded from spatially distributed electrodes, and their channel relationships reflect coordinated neural activity across different cortical regions. These spatial dependencies, together with temporal changes in neural responses, provide important structural cues for visual decoding. However, many existing methods represent EEG signals as flattened vectors or generic temporal sequences, weakening electrode-level topology and coordinated neural dynamics.
Wu \textit{et al.} \cite{wu2025bridging} introduce spatial priors on the vision side, but do not explicitly model EEG electrode topology. Zeng \textit{et al.} \cite{zeng2023dm} and Li \textit{et al.} \cite{li2024visual} mainly focus on global EEG-to-visual alignment, without preserving channel-level dependencies. Xiao \textit{et al.} \cite{xiao2025eeg} model temporal variation, but spatial context among electrodes remains underexplored. These limitations may reduce the ability to capture coherent neural patterns that evolve across brain regions and time.
To address this issue, we propose a dual graph network that exploits 3D spatial topology and temporal dependencies to model EEG connectivity and dynamic neural evolution. By jointly modeling spatial structure and temporal continuity, our method learns more expressive EEG representations for visual decoding.

\begin{figure*}[t]
\centering
\includegraphics[width=0.92\linewidth]{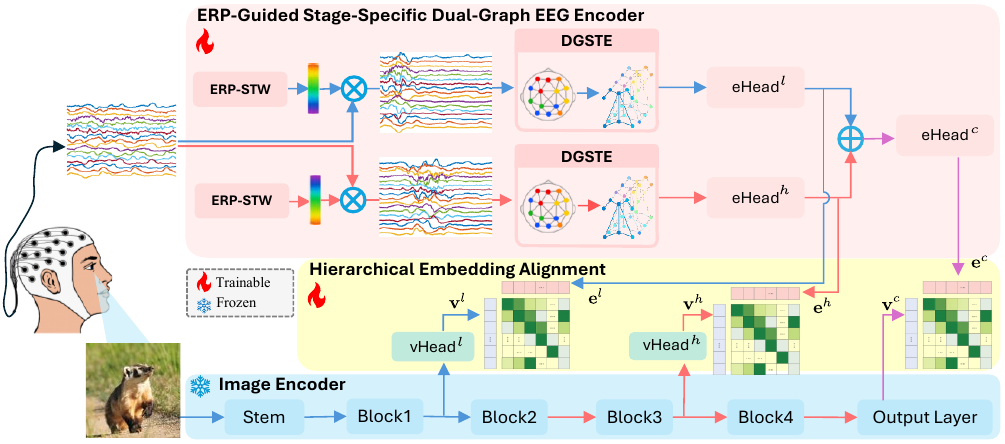} 
\caption{Overview of the proposed hierarchical EEG-visual embedding alignment framework. The upper branch (pink) processes EEG signals, incorporating the proposed ERP-guided Stage-specific Temporal Weighting (EPR-STW) and Dual-Graph Spatiotemporal Encoding (DGSTE) for multi-level EEG feature extraction. The lower branch (blue) employs a frozen OpenCLIP RN50 backbone to extract multi-level visual features, with trainable projection heads mapping intermediate features into the corresponding embedding spaces. Hierarchical contrastive learning aligns EEG and visual representations at low-level, high-level, and category-level semantic stages.  The symbol $\otimes$ denotes element-wise multiplication with broadcasting along the channel dimension, and $\oplus$ denotes element-wise addition.}
\label{fig1:framework}
\end{figure*}

\section{Proposed Method}

This study integrates neuroscientific insights \cite{graumann2022spatiotemporal, felleman1991distributed, kappenman2021erp, bentin1996electrophysiological, thorpe1996speed, luck2011oxford} into EEG based brain decoding. We propose a hierarchical architecture that progressively enhances decoding from shallow to deep representations. A multi level feature alignment enables stage-wise learning and aligns EEG with visual semantics at different levels. Guided by temporal visual processing studies \cite{kappenman2021erp, xu2021review, goodale1992separate}, we further introduce temporal distinguishing attention and a dual graph network to model joint spatial and temporal dependencies.
The overall framework is illustrated in Fig.~\ref{fig1:framework}.

\subsection{Hierarchical Embedding Alignment Framework}
We propose a hierarchical EEG-visual feature alignment framework that progressively models low-level, high-level, and category-level representations. Specifically, we design a three-level contrastive learning scheme that explicitly aligns EEG features with corresponding visual representations, corresponding to the three CLIP losses illustrated in Fig.~\ref{fig1:framework}.

Let denote each training sample as a pair $(v, e)$, where $v \in \mathbf{v}$  represents the visual stimulus (i.e., the input image) and $e \in \mathbf{e}$ denotes the corresponding EEG brain signal. Here, $\mathbf{v}$ and $\mathbf{e}$ stand for a batch of visual and EEG inputs used during model training. We define $\mathbf{e}^l$ as the early-stage features extracted from a batch of EEG signals and $\mathbf{v}^l$ as the corresponding low-level visual features extracted from the image; $\mathbf{e}^h$ as the late-stage EEG features and $\mathbf{v}^h$ as the corresponding high-level visual features; and $\mathbf{e}^c$ as the category-level semantic features in the EEG, with $\mathbf{v}^c$ representing the corresponding category-related visual representations. 
Given a batch of EEG features $\mathbf{E}=\{e_i\}_{i=1}^{B}$ and visual features 
$\mathbf{V}=\{v_i\}_{i=1}^{B}$, the CLIP-style symmetric contrastive loss is defined as:
\begin{equation}
\begin{aligned}
f_{\text{Clip-Loss}}(\mathbf{E},\mathbf{V})
=&
-\frac{1}{B}\sum_{i=1}^{B}
\log
\frac{
\exp \left( \mathrm{sim}(e_i,v_i) \right)
}{
\sum_{j=1}^{B}
\exp \left( \mathrm{sim}(e_i,v_j) \right)
}
\\
&-
\frac{1}{B}\sum_{i=1}^{B}
\log
\frac{
\exp \left( \mathrm{sim}(e_i,v_i) \right)
}{
\sum_{j=1}^{B}
\exp \left( \mathrm{sim}(e_j,v_i) \right)
},
\end{aligned}
\label{eq:clip_loss}
\end{equation}
where $\mathrm{sim}(\cdot,\cdot)$ denotes cosine similarity.
Our objective is to align the EEG representations at these three hierarchical levels with their corresponding visual features, formulated as follows:

\begin{align}
\mathcal{L}_{\text{Clip}}^l 
&= f_{\text{Clip-Loss}}(\mathbf{e}^l, \mathbf{v}^l), \label{eq:clip_l}\\
\mathcal{L}_{\text{Clip}}^h 
&= f_{\text{Clip-Loss}}(\mathbf{e}^h, \mathbf{v}^h), \label{eq:clip_h}\\
\mathcal{L}_{\text{Clip}}^c 
&= f_{\text{Clip-Loss}}(\mathbf{e}^c, \mathbf{v}^c), \label{eq:clip_c}\\
\mathcal{L}_{\text{Total}} 
&= \mathcal{L}_{\text{Clip}}^l 
 + \mathcal{L}_{\text{Clip}}^h 
 + \mathcal{L}_{\text{Clip}}^c.
\label{eq:total_loss}
\end{align}

In our implementation, we adopt the pretrained Open-CLIP RN50 model~\cite{ilharco_gabriel_2021_5143773} as the image encoder. Specifically, as shown in Fig.~\ref{fig1:framework}, Block~1 is used to extract low-level visual features \(\mathbf{v}^l\), Block~3 captures high-level features \(\mathbf{v}^h\), and the final output layer provides the category-level embedding \(\mathbf{v}^c\).

\subsection{ERP-Guided Stage-Specific Temporal Weighting Module}

Neuroscientific studies have shown that the brain’s focus during visual perception evolves over time, with distinct cognitive processes dominating different temporal stages \cite{proverbio2007emergence, kappenman2021erp, xu2021review, luck2011oxford}. Early stages of visual processing are primarily associated with low level feature extraction, while later stages progressively engage higher level semantic representations. This stage-wise processing mechanism implies that EEG signals exhibit heterogeneous attention patterns across the temporal dimension. In other words, EEG signals encode temporally differentiated visual information, with varying attentional emphasis across distinct time windows.

\begin{figure}
\centering
\includegraphics[width=0.8\columnwidth]{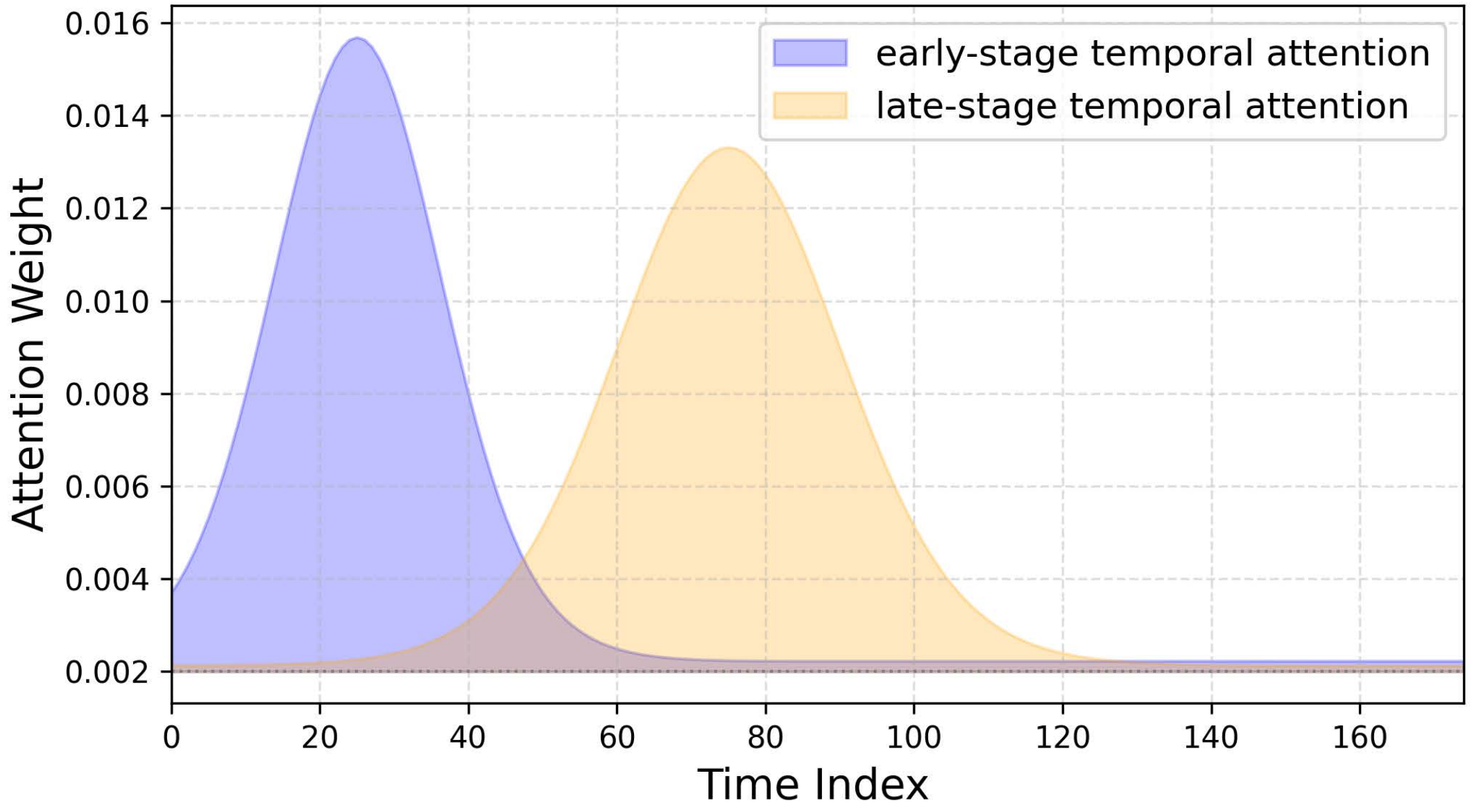} 
\caption{Visualisation of the proposed temporal-distinguishing attention. The early-stage temporal attention emphasises earlier ERP windows associated with low-level visual processing, while the late-stage temporal attention focuses on later time periods corresponding to higher-level semantic processing.}
\label{fig2:temporal_weight}
\end{figure}

To model such temporal heterogeneity in visual perception, we propose a simple yet effective Gaussian like temporal attention mechanism that mimics the temporal characteristics of ERPs~\cite{proverbio2007emergence, luck2011oxford}. As illustrated in Fig.~\ref{fig2:temporal_weight}, the Gaussian like temporal attention is defined as
\begin{equation}
    \alpha_k(t)
    =
    \frac{
        \tilde{\alpha}_k(t)
    }{
        \displaystyle\sum_{s=0}^{T-1} \tilde{\alpha}_k(s)
    },
\end{equation}
with
\begin{equation}
    \tilde{\alpha}_k(t)
    =
    \exp\!\left(
        -\frac{1}{2}
        \left(
            \frac{t - \mu_k}{\sigma_k}
        \right)^{2}
    \right)
    + \beta,
\end{equation}
where 
$k \in \{0, 1\}$ indexes the early and late stages, respectively, and $t \in \{0, \ldots, T-1\}$ denotes the time index. The constant $\beta = 0.25$ is introduced to prevent vanishing attention.

Following ERP-based EEG analysis in prior neuroscience studies \cite{proverbio2007emergence, luck2011oxford, kappenman2021erp}, we adopt $(\mu_0, \sigma_0) = (25, 15)$ to model early stage neural responses and $(\mu_1, \sigma_1) = (75, 20)$ to capture late stage responses. Accordingly, the early stage temporal attention is denoted as $\boldsymbol{\alpha}_0 = (\alpha_0(0), \ldots, \alpha_0(T-1))$, while the late stage temporal attention is denoted as $\boldsymbol{\alpha}_1 = (\alpha_1(0), \ldots, \alpha_1(T-1))$.
As shown in Fig.~\ref{fig1:framework}, these temporal attentions are applied to two parallel branches of the network. One branch emphasises early stage temporal attention to facilitate learning of low level visual representations, while the other branch focuses on late stage temporal attention to enhance higher level semantic feature learning. Specifically, given an EEG signal $e_i \in \mathbb{R}^{C \times T}$, where $C$ denotes the number of electrode channels and $T$ denotes the number of time points, the temporal attention is applied via element wise multiplication with broadcasting along the channel dimension
\begin{equation}
    \tilde{e}_i = e_i \otimes \boldsymbol{\alpha}_k,
\end{equation}
where $\otimes$ denotes element wise multiplication with channel wise broadcasting.

\subsection{Dual-Graph Spatiotemporal Encoding (DGSTE)}

Considering the strong spatiotemporal dependencies inherent in EEG signals, we introduce a dual graph module based on ChebyNet \cite{defferrard2016convolutional}. The proposed module consists of a spatial ChebyNet (sCNet) and a temporal ChebyNet (tCNet), and is applied to the two parallel branches described above to enhance spatiotemporal feature modeling at both the early and late stages of visual perception.

\begin{figure}
    \centering

    \begin{minipage}[t]{0.50\columnwidth}
        \centering
        \includegraphics[width=\linewidth]{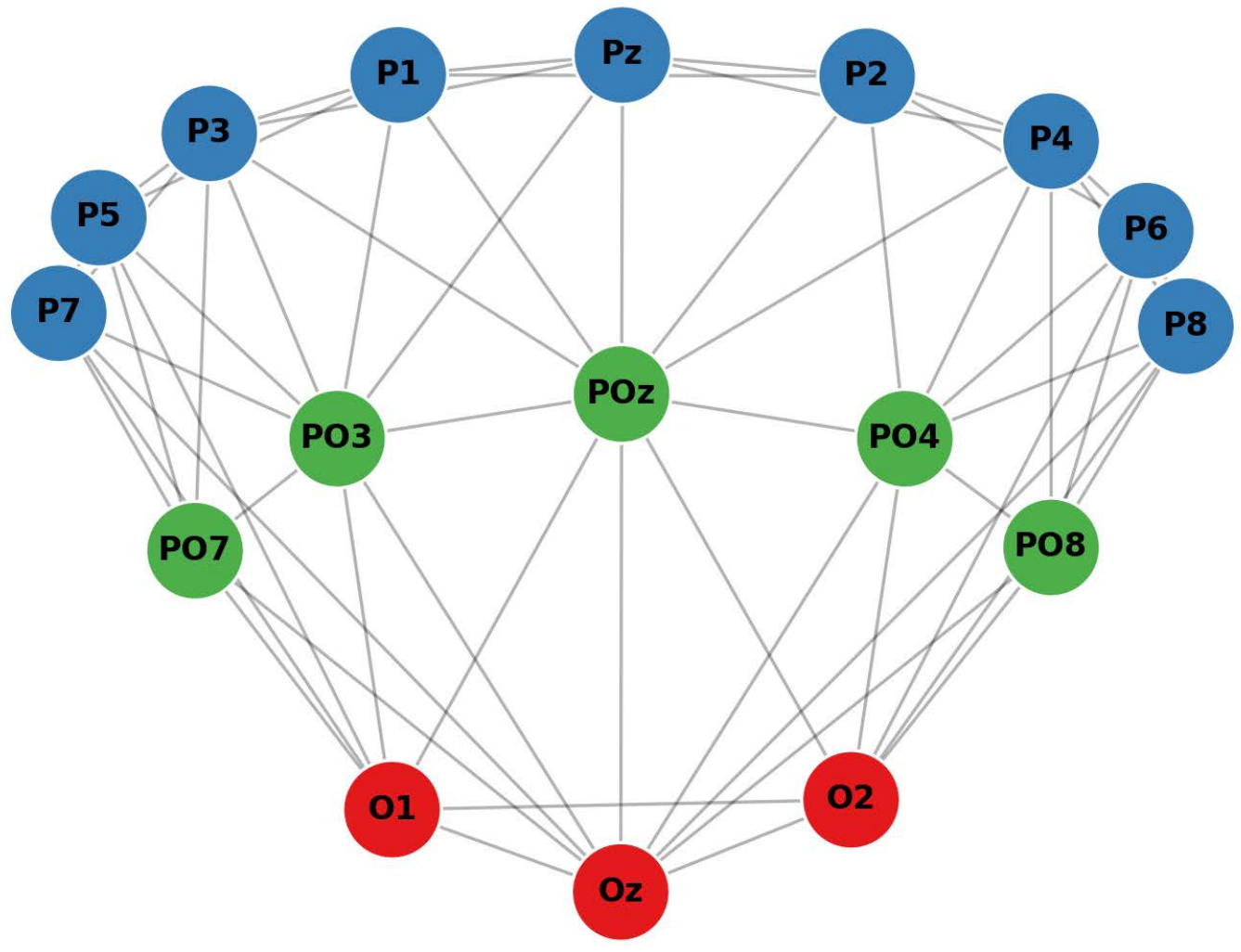}
        \vspace{1mm}
        \textbf{(a)}
    \end{minipage}
    \hfill
    \begin{minipage}[t]{0.38\columnwidth}
        \centering
        \includegraphics[width=\linewidth]{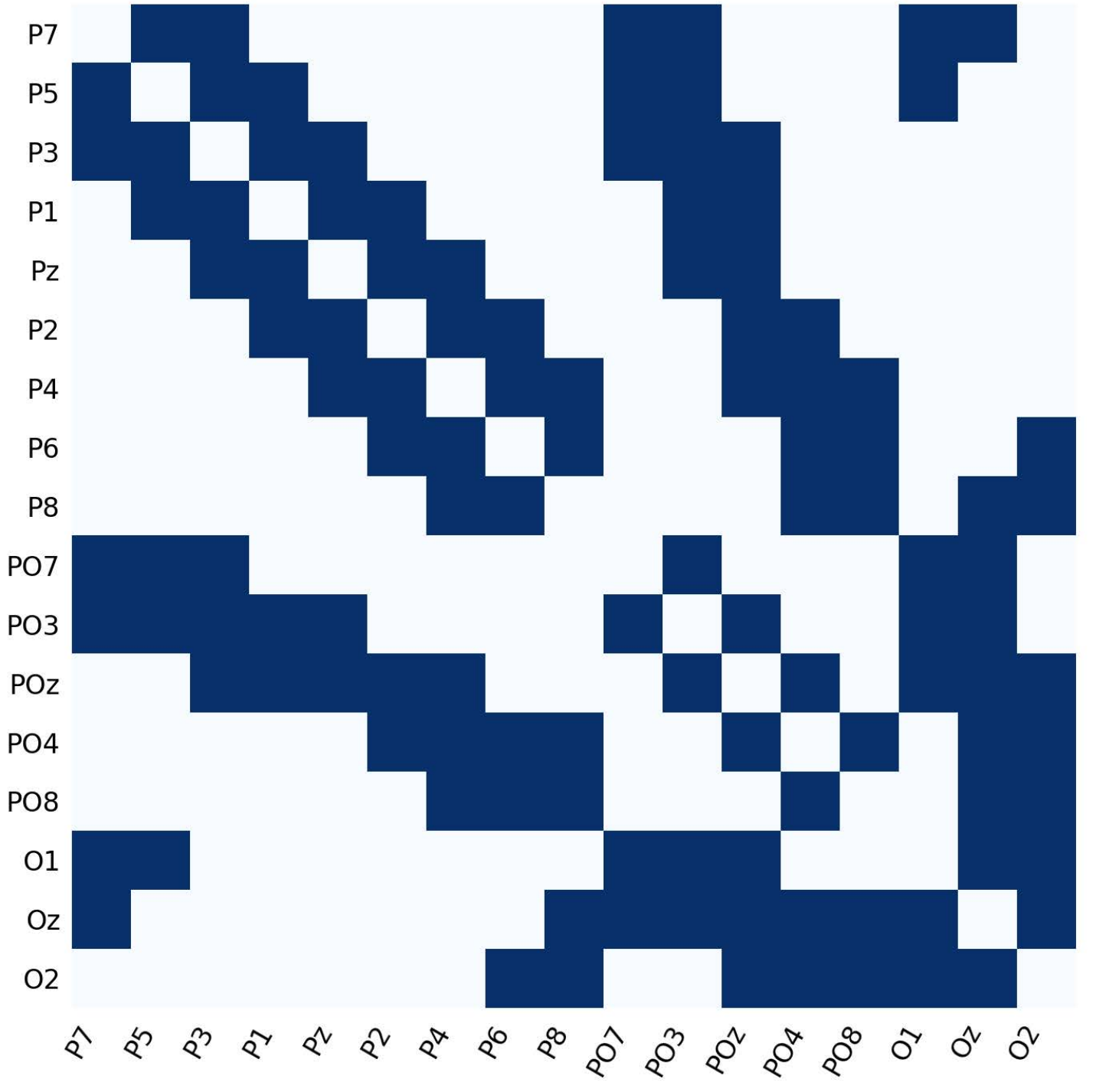}
        \vspace{1mm}
        \textbf{(b)}
    \end{minipage}

    \caption{Visualisation of the spatial graph used in the sCNet. 
    (a) Spatial graph of EEG electrodes constructed using the proposed scheme. 
    (b) Corresponding adjacency matrix employed in the sCNet, where each row and column represents an electrode and nonzero entries indicate neighbouring connections.}
    \label{fig:sCNet_combined}
\end{figure}

The sCNet models spatial dependencies by representing each EEG electrode \footnote{17 channels primarily associated with visual responses \cite{gifford2022large}: P7, P5, P3, P1, Pz, P2, P4, P6, P8, PO7, PO3, POz, PO4, PO8, O1, Oz, and O2.} as a graph node, with its temporal signal serving as the node feature. The spatial graph is constructed using a $K$ nearest neighbours strategy based on the 3D electrode coordinates provided by MNE \cite{gramfort2013meg}. To balance graph effectiveness and computational efficiency, $K$ is set to 6 and validated through ablation studies (see Table~\ref{tab:intra-sub-different-K} in Sec. \ref{sec:K-effect}). An undirected graph is formed by connecting electrodes if either appears in the other’s neighbour set, which preserves spatial topology while ensuring sufficient connectivity. The resulting electrode layout and adjacency matrix are shown in Fig.~\ref{fig:sCNet_combined}.
For the early and late branches, Chebyshev graph convolutions with different polynomial orders are employed according to neuroscientific attention mechanisms. Specifically, an order of three is used in the early branch to emphasise low level features, while an order of five is adopted in the late branch to aggregate information from a broader neighbourhood and learn higher level semantic representations.

Similarly, the tCNet models temporal dependencies by treating each time point as a node, with the electrode dimension serving as the feature vector. Each node is connected only to its immediate predecessor and successor in the temporal sequence, forming a locally connected temporal graph. In both branches, we apply Chebyshev graph convolutions with a polynomial order of three on the temporal graph, enabling the tCNet to explicitly capture sequential interactions in EEG signals. This design preserves local temporal ordering while expanding the receptive field, thereby effectively integrating temporal contextual information.

\section{Experiments and Results}

\subsection{Experimental Setup}
\subsubsection{Dataset}
\label{sec:dataset}

All experiments are conducted on two benchmark datasets, THINGS-EEG~\cite{gifford2022large} and THINGS-MEG~\cite{hebart2023things}. THINGS-EEG is used as the primary benchmark for EEG-based visual decoding. It comprises EEG recordings from 10 subjects covering 1,654 visual concepts. In the \textbf{training set}, each concept is represented by 10 distinct images, with each image presented 4 times, resulting in 66,160 EEG trials per subject. The \textbf{test set} contains 200 unseen concepts, each associated with a single image repeated 80 times, yielding 16,000 trials per subject. EEG signal preprocessing follows the protocols described in~\cite{song2024decoding,wu2025bridging}.

To further evaluate the generality of the proposed framework beyond EEG signals, we additionally conduct experiments on THINGS-MEG~\cite{hebart2023things}. THINGS-MEG provides MEG recordings collected under a visual stimulus recognition paradigm and is used as an auxiliary benchmark to assess whether the proposed hierarchical alignment and spatiotemporal modeling strategy can generalize to another neural modality.

Two widely used experimental settings are adopted: I) \textbf{intra-subject 200-way zero-shot}, where the model is trained on the training set and evaluated on the test set of the same subject; and II) \textbf{inter-subject 200-way zero-shot}, where the model is trained exclusively on the training sets of other subjects and evaluated on the test set of the target subject.

\subsubsection{Baselines}
We compare the proposed method with eight state-of-the-art EEG visual decoding approaches published primarily in the past two years in top-tier venues, including 
Wu \textit{et al.}~\cite{wu2025bridging} (CVPR\textquotesingle25),
Zhang \textit{et al.}~\cite{zhang2025cognitioncapturer} (AAAI\textquotesingle25),
Zhang \textit{et al.}~\cite{zhang2025category} (IJCAI\textquotesingle25),
Shi \textit{et al.}~\cite{shi2025brainalign} (MICCAI\textquotesingle25),
Li \textit{et al.}~\cite{li2024visual} (NeurIPS\textquotesingle24),
Song \textit{et al.}~\cite{song2024decoding} (ICLR\textquotesingle24),
Wei \textit{et al.}~\cite{wei2024mb2c} (ACM MM\textquotesingle24), and 
Du \textit{et al.}~\cite{du2023decoding} (TPAMI\textquotesingle23).  
For THINGS-MEG, we include the baselines that report MEG results under the corresponding evaluation protocol.
Performance is evaluated using the widely adopted Top-1 and Top-5 accuracy metrics\footnote{Top-$n$ accuracy measures the proportion of test samples for which the ground-truth class appears among the model’s top-$n$ predictions.}.

\subsubsection{Key Implementation Details}

Our hierarchical EEG-visual embedding alignment framework takes an EEG segment $x\in\mathbb{R}^{B\times C\times T}$ with $C=17$ and $T=175$ time points.
For each stage, we extract spatio-temporal EEG representations with a graph-based encoder and align them to multi-level visual embeddings from RN50, where the stage-wise features are finally fused into a 1024-dimensional EEG embedding for contrastive learning. For clarity and reproducibility, the complete architectural specification is summarized in Table~\ref{tab:architecture}. The model is trained and evaluated on a single NVIDIA A100 GPU using PyTorch. We adopt a pretrained Open-CLIP RN50 \cite{ilharco_gabriel_2021_5143773} as the visual feature extractor, with its parameters frozen. Optimisation is performed using AdamW with a learning rate of 0.0001 and a batch size of 1024. The model is trained for 50 epochs with a fixed random seed of 42, and the same hyperparameter settings are used for both intra-subject and inter-subject experiments. 

\begin{table*}
\centering
\small
\setlength{\tabcolsep}{6pt}
\renewcommand{\arraystretch}{1.5}
\caption{Architecture and hyper-parameters of the proposed hierarchical EEG-visual embedding alignment framework}
\label{tab:architecture}
\begin{tabular}{l l}
\hline
\textbf{Module} & \textbf{Setting} \\
\hline
EEG input & $x \in \mathbb{R}^{B \times C \times T}$, $C=17$ vision-related channels \\
Temporal length & $T = 175$\\
\hline
Spatial graph (channel) & KNN graph built from 3D electrode coordinates \\
Vision-related channels & \{P7,P5,P3,P1,Pz,P2,P4,P6,P8,PO7,PO3,POz,PO4,PO8,O1,Oz,O2\} \\
KNN neighbors & $K=6$  \\
Spatial edges & \texttt{edge\_index} $\in \mathbb{R}^{2 \times E}$ (batched by offset per sample) \\
\hline
Temporal graph & 1D chain graph over time indices $t \in [0,T-1]$ \\
Temporal neighbors & immediate predecessor and successor, i.e.,  $K' =1$ (connect to $t\pm1$) \\
Temporal edges & \texttt{edge\_index1} $\in \mathbb{R}^{2 \times E_t}$ (batched by offset per sample) \\
\hline
GNN backbone & \texttt{ChebConv} from \texttt{torch\_geometric.nn}\\
Spatial ChebConv & \texttt{ChebConv}: in=$T$, out=$T$, order $n \in \{3,5\}$ (early/late) \\
Temporal ChebConv & \texttt{ChebConv}: in=$C$, out=$C$, order $n{=}3$ per stage\\
\hline
Flatten + MLP encoder (eHead$^{l}$/eHead$^{h}$ ) & Linear($C\cdot T \rightarrow d$) + GELU + LayerNorm \\
Projection dims & $d \in \{256, 1024\}$ (early stage:256, late stage:1024) \\
\hline
Fusion head (eHead$^{c}$) & Concatenate + Linear($256+1024 \rightarrow 1024$) \\
Output embedding & fused EEG embedding: $z \in \mathbb{R}^{B \times 1024}$ \\
\hline
Image feature vHead$^{l}$ & Linear(256$\rightarrow$256) + ReLU + Linear(256$\rightarrow$256) \\
Image feature vHead$^{h}$ & Linear(1024$\rightarrow$1024) + ReLU + Linear(1024$\rightarrow$1024) \\
Normalization & $L_2$ normalization on projected image features \\
Temperature & learnable logit scale: $\log(1/0.07)$ initialization; Softplus applied \\
\hline
\end{tabular}
\end{table*}

\subsection{Accuracy Comparison with Baseline Methods}
\subsubsection{Intra-subject Experiments}
Table~\ref{tab:sub-dependent} presents the intra-subject 200-way zero-shot results in terms of both Top-1 and Top-5 accuracy. Our method achieves the best overall performance across the two metrics, obtaining an average Top-1 accuracy of \textbf{56.7\%} and an average Top-5 accuracy of \textbf{85.0\%}. For Top-1 accuracy, our method ranks first on all 10 subjects and improves the average accuracy by \textbf{5.8} percentage points over the strongest baseline, Wu \textit{et al.}~\cite{wu2025bridging} (CVPR\textquotesingle25). For Top-5 accuracy, our method also achieves the highest average performance, exceeding Wu \textit{et al.}~\cite{wu2025bridging} by \textbf{5.3} percentage points. Compared with other recent methods, such as Zhang \textit{et al.}~\cite{zhang2025cognitioncapturer} (AAAI\textquotesingle25) and Zhang \textit{et al.}~\cite{zhang2025category} (IJCAI\textquotesingle25), our method also shows clear advantages. Notably, our approach exceeds \textbf{60\%} Top-1 accuracy on Sub-08 and Sub-10, and surpasses \textbf{90\%} Top-5 accuracy on Sub-06 and Sub-08. These results demonstrate the strong intra-subject generalization ability of the proposed framework and confirm the effectiveness of hierarchical embedding alignment for EEG-based visual decoding.

\subsubsection{Inter-subject Experiments}
Table~\ref{tab:sub-independent} reports the inter-subject 200-way zero-shot results in terms of both Top-1 and Top-5 accuracy. This setting is considerably more challenging than the intra-subject case, since the model is required to generalize to unseen individuals. For Top-1 accuracy, our method achieves the highest average performance of \textbf{13.5\%}, improving upon the strongest baseline, Wu \textit{et al.}~\cite{wu2025bridging} (CVPR\textquotesingle25), by \textbf{1.1} percentage points. The improvement is also clear compared with Li \textit{et al.}~\cite{li2024visual} (NeurIPS\textquotesingle24) and Du \textit{et al.}~\cite{du2023decoding} (TPAMI\textquotesingle23). For Top-5 accuracy, our method obtains an average accuracy of \textbf{33.7\%}, matching the best-performing baseline Li \textit{et al.}~\cite{li2024visual} and outperforming Wu \textit{et al.}~\cite{wu2025bridging} and Wei \textit{et al.}~\cite{wei2024mb2c}. These results demonstrate that the proposed framework achieves strong cross-subject generalization and attains state-of-the-art or highly competitive performance under the challenging inter-subject setting.
\begin{table*}
    \centering
    \caption{Subject-dependent Top-1 and Top-5 accuracy (\%) in 200-way zero-shot classification.}
    \label{tab:sub-dependent}
    \setlength{\tabcolsep}{4pt}
    \renewcommand{\arraystretch}{1.1}
    \resizebox{\textwidth}{!}
    {%
        \begin{tabular}{llccccccccccc}
            \toprule
            \textbf{Metrics} & \textbf{Methods} 
            & \textbf{Sub01} & \textbf{Sub02} & \textbf{Sub03} & \textbf{Sub04} & \textbf{Sub05} 
            & \textbf{Sub06} & \textbf{Sub07} & \textbf{Sub08} & \textbf{Sub09} & \textbf{Sub10} & \textbf{Avg.}\\
            \midrule

            \multirow{9}{*}{\makecell{Top-1\\Accuracy}}
            & \citet{du2023decoding} (TPAMI\textquotesingle23) 
            & 6.1 & 4.9 & 5.6 & 5.0 & 4.0 & 6.0 & 6.5 & 8.8 & 4.3 & 7.0 & 5.8 \\
            & \citet{song2024decoding} (ICLR\textquotesingle23) 
            & 12.3 & 10.4 & 13.1 & 16.4 & 8.0 & 14.1 & 15.2 & 20.0 & 13.3 & 14.9 & 13.8 \\
            & \citet{li2024visual} (NeurIPS\textquotesingle24) 
            & 25.6 & 22.0 & 25.0 & 31.4 & 12.9 & 21.3 & 30.5 & 38.8 & 34.4 & 29.1 & 27.1 \\
            & \citet{wei2024mb2c} (ACM MM\textquotesingle24) 
            & 23.7 & 22.7 & 26.3 & 34.8 & 21.3 & 31.0 & 25.0 & 39.0 & 27.5 & 33.2 & 28.5 \\
            & \citet{shi2025brainalign} (MICCAI\textquotesingle25) 
            & 32.0 & 25.5 & 34.0 & 37.0 & 22.0 & 27.0 & 28.5 & 43.0 & 26.5 & 30.5 & 30.6\\
            & \citet{zhang2025category} (IJCAI\textquotesingle25) 
            & 33.0 & 28.0 & 33.5 & 36.0 & 26.0 & 30.5 & 34.0 & 43.0 & 31.5 & 38.5 & 33.4 \\
            & \citet{zhang2025cognitioncapturer} (AAAI\textquotesingle25) 
            & 31.4 & 31.4 & 38.2 & 40.4 & 24.4 & 34.8 & 34.7 & 48.1 & 37.4 & 35.6 & 35.6 \\
            & \citet{wu2025bridging} (CVPR\textquotesingle25) 
            & 41.2 & 51.2 & 51.2 & 51.1 & 42.2 & \textbf{57.5} & 49.0 & 58.6 & 45.1 & 61.5 & 50.9 \\
            & Ours 
            & \textbf{52.0} & \textbf{57.5} & \textbf{55.5} & \textbf{56.5} & \textbf{49.0} 
            & \textbf{57.5} & \textbf{55.0} & \textbf{66.0} & \textbf{54.5} & \textbf{63.0} & \textbf{56.7} \\
            \midrule
            \midrule

            \multirow{9}{*}{\makecell{Top-5\\Accuracy}}
            & \citet{du2023decoding} (TPAMI\textquotesingle23) 
            & 17.9 & 14.9 & 17.4 & 15.1 & 13.4 & 18.2 & 20.4 & 23.7 & 14.0 & 19.7 & 17.5 \\
            & \citet{song2024decoding} (ICLR\textquotesingle23) 
            & 36.6 & 33.9 & 39.0 & 47.0 & 26.9 & 40.6 & 42.1 & 49.9 & 37.1 & 41.9 & 39.5 \\
            & \citet{li2024visual} (NeurIPS\textquotesingle24) 
            & 60.4 & 54.5 & 62.4 & 60.9 & 43.0 & 51.1 & 61.5 & 72.0 & 51.5 & 63.5 & 58.1 \\
            & \citet{wei2024mb2c} (ACM MM\textquotesingle24) 
            & 56.3 & 50.5 & 60.2 & 67.0 & 53.0 & 62.3 & 54.8 & 69.3 & 59.3 & 70.8 & 60.4 \\
            & \citet{shi2025brainalign} (MICCAI\textquotesingle25) 
            & 63.0 & 59.0 & 69.0 & 57.0 & 46.0 & 47.5 & 59.5 & 74.5 & 57.5 & 66.0 & 59.9\\
            & \citet{zhang2025category} (IJCAI\textquotesingle25) 
            & 58.5 & 56.5 & 61.0 & 68.0 & 48.0 & 62.5 & 62.5 & 73.5 & 58.5 & 69.0 & 61.8 \\
            & \citet{zhang2025cognitioncapturer} (AAAI\textquotesingle25) 
            & \textbf{79.7} & 77.8 & 85.7 & \textbf{85.8} & 66.3 & 78.8 & 81.0 & 88.6 & 79.4 & 79.3 & 80.2 \\
            & \citet{wu2025bridging} (CVPR\textquotesingle25) 
            & 70.5 & 80.9 & 82.0 & 76.9 & 72.8 & 83.5 & 79.9 & 85.8 & 76.2 & 88.2 & 79.7 \\
            & Ours 
            & 75.5 & \textbf{86.0} & \textbf{89.5} & 84.5 & \textbf{78.5} 
            & \textbf{90.5} & \textbf{84.5} & \textbf{91.0} & \textbf{82.5} & 87.0 & \textbf{85.0} \\
            \bottomrule
        \end{tabular}%
    }
\end{table*}

\begin{table*}
    \centering
    \caption{Subject-independent Top-1 and Top-5 accuracy (\%) in 200-way zero-shot classification. ``--'' indicates that subject-wise results were not reported in the corresponding paper. Note that some methods were designed exclusively for the intra-subject setting.}
    \label{tab:sub-independent}
    \setlength{\tabcolsep}{4pt}
    \renewcommand{\arraystretch}{1.1}
    \resizebox{\textwidth}{!}
    {%
        \begin{tabular}{llccccccccccc}
            \toprule
            \textbf{Metrics} & \textbf{Methods} 
            & \textbf{Sub01} & \textbf{Sub02} & \textbf{Sub03} & \textbf{Sub04} & \textbf{Sub05} 
            & \textbf{Sub06} & \textbf{Sub07} & \textbf{Sub08} & \textbf{Sub09} & \textbf{Sub10} & \textbf{Avg.}\\
            \midrule

            \multirow{7}{*}{\makecell{Top-1\\Accuracy}}
            & \citet{du2023decoding} (TPAMI\textquotesingle23) 
            & 2.3 & 1.5 & 1.4 & 1.7 & 1.5 & 1.8 & 2.1 & 2.2 & 1.6 & 2.3 & 1.8 \\
            & \citet{song2024decoding} (ICLR\textquotesingle23) 
            & 7.6 & 5.9 & 6.0 & 6.3 & 4.4 & 5.6 & 5.6 & 6.3 & 5.7 & 8.4 & 6.2 \\
            & \citet{li2024visual} (NeurIPS\textquotesingle24) 
            & 10.5 & 7.1 & \textbf{11.9} & 14.7 & 7.0 & 11.1 & \textbf{16.1} & \textbf{15.0} & 4.9 & \textbf{20.5} & 11.9 \\
            & \citet{wei2024mb2c} (ACM MM\textquotesingle24) 
            & 10.5 & 11.3 & 8.8 & 13.7 & 10.7 & 12.2 & 11.5 & 12.0 & 12.2 & 16.2 & 11.9 \\
            & \citet{shi2025brainalign} (MICCAI\textquotesingle25) 
            & -- & -- & -- & -- & -- & -- & -- & -- & -- & -- & 12.4 \\
            & \citet{wu2025bridging} (CVPR\textquotesingle25) 
            & 11.5 & 15.5 & 9.8 & 13.0 & 8.8 & 11.7 & 10.2 & 12.2 & \textbf{15.5} & 16.0 & 12.4 \\
            & Ours 
            & \textbf{14.0} & \textbf{16.5} & 8.5 & \textbf{15.0} & \textbf{11.0} 
            & \textbf{14.0} & 12.0 & 12.0 & 12.5 & 19.0 & \textbf{13.5} \\
            \midrule
            \midrule

            \multirow{7}{*}{\makecell{Top-5\\Accuracy}}
            & \citet{du2023decoding} (TPAMI\textquotesingle23) 
            & 8.0 & 6.3 & 5.9 & 6.7 & 5.6 & 7.2 & 8.1 & 7.6 & 6.4 & 8.5 & 7.0 \\
            & \citet{song2024decoding} (ICLR\textquotesingle23) 
            & 22.8 & 20.5 & 22.3 & 20.7 & 18.3 & 22.2 & 19.7 & 22.0 & 17.6 & 28.3 & 21.4 \\
            & \citet{li2024visual} (NeurIPS\textquotesingle24) 
            & 26.8 & 24.8 & \textbf{33.8} & \textbf{39.4} & 23.9 & \textbf{35.8} 
            & \textbf{43.5} & \textbf{40.3} & 22.7 & \textbf{46.5} & \textbf{33.7} \\
            & \citet{wei2024mb2c} (ACM MM\textquotesingle24) 
            & 28.2 & 32.8 & 27.7 & 33.5 & 27.5 & 33.2 & 31.8 & 32.2 & 31.3 & 42.2 & 32.0 \\
            & \citet{shi2025brainalign} (MICCAI\textquotesingle25) 
            & -- & -- & -- & -- & -- & -- & -- & -- & -- & -- & 30.3 \\
            & \citet{wu2025bridging} (CVPR\textquotesingle25) 
            & 29.7 & 40.0 & 27.0 & 32.3 & \textbf{33.8} & 31.0 & 23.8 & 32.2 & \textbf{40.5} & 43.5 & 33.4 \\
            & Ours 
            & \textbf{34.5} & \textbf{43.0} & 23.0 & 35.0 & 30.5 & 32.5 
            & 29.0 & 31.5 & 33.0 & 44.5 & \textbf{33.7} \\
            \bottomrule
        \end{tabular}%
    }
\end{table*}

\begin{table*}
    \centering
    \caption{THINGS-MEG Top-1 and Top-5 accuracy (\%) in 200-way zero-shot classification under subject-dependent and subject-independent settings.}
    \label{tab:meg-results}
    \setlength{\tabcolsep}{4pt}
    \renewcommand{\arraystretch}{1.1}
    \begin{tabular*}{\textwidth}{@{\extracolsep{\fill}} lllccccc}
        \toprule
        \textbf{Settings} & \textbf{Metrics} & \textbf{Methods} 
        & \textbf{Sub01} & \textbf{Sub02} & \textbf{Sub03} & \textbf{Sub04} & \textbf{Avg.}\\
        \midrule

        \multirow{8}{*}{\makecell{Subject-\\dependent}}
        & \multirow{4}{*}{\makecell{Top-1\\Accuracy}}
        & \citet{song2024decoding} (ICLR\textquotesingle23)
        & 9.6 & 18.5 & 14.2 & 9.0 & 12.8 \\
        & & \citet{shi2025brainalign} (MICCAI\textquotesingle25)
        & -- & -- & -- & -- & 9.1 \\
        & & \citet{wu2025bridging} (CVPR\textquotesingle25)
        & 15.0 & 46.0 & 27.3 & 18.5 & 26.7 \\
        & & Ours
        & \textbf{17.0} & \textbf{52.0} & \textbf{33.0} & \textbf{19.5} & \textbf{30.4} \\
        \cmidrule(lr){2-8}

        & \multirow{4}{*}{\makecell{Top-5\\Accuracy}}
        & \citet{song2024decoding} (ICLR\textquotesingle23)
        & 27.8 & 47.8 & 41.6 & 26.6 & 36.0 \\
        & & \citet{shi2025brainalign} (MICCAI\textquotesingle25)
        & -- & -- & -- & -- & 27.1 \\
        & & \citet{wu2025bridging} (CVPR\textquotesingle25)
        & 38.0 & 80.5 & 59.0 & 43.5 & 55.2 \\
        & & Ours
        & \textbf{41.5} & \textbf{84.0} & \textbf{63.0} & \textbf{48.0} & \textbf{59.1} \\
        \midrule
        \midrule

        \multirow{4}{*}{\makecell{Subject-\\independent}}
        & \multirow{2}{*}{\makecell{Top-1\\Accuracy}}
        & \citet{wu2025bridging} (CVPR\textquotesingle25)
        & \textbf{2.0} & 1.5 & 2.7 & \textbf{2.5} & 2.2 \\
        & & Ours
        & \textbf{2.0} & \textbf{2.5} & \textbf{3.0} & 1.5 & \textbf{2.3} \\
        \cmidrule(lr){2-8}

        & \multirow{2}{*}{\makecell{Top-5\\Accuracy}}
        & \citet{wu2025bridging} (CVPR\textquotesingle25)
        & \textbf{5.7} & \textbf{17.2} & \textbf{10.5} & \textbf{8.0} & \textbf{10.4} \\
        & & Ours
        & 4.0 & 16.0 & 10.0 & 4.5 & 8.6 \\
        \bottomrule
    \end{tabular*}
    \begin{tablenotes}
    \item[*] Note that most methods were originally designed for the THINGS-EEG dataset and have not reported results on the THINGS-MEG dataset.
    \end{tablenotes}
\end{table*}

\subsection{Evaluation on THINGS-MEG}

To further evaluate the generality of the proposed framework beyond EEG signals, we conduct additional experiments on the THINGS-MEG dataset~\cite{hebart2023things}. Table~\ref{tab:meg-results} reports the 200-way zero-shot results under both subject-dependent and subject-independent settings. In the subject-dependent setting, our method consistently achieves the best performance across all four subjects. Specifically, it obtains an average Top-1 accuracy of \textbf{30.4\%} and an average Top-5 accuracy of \textbf{59.1\%}. Compared with the strongest baseline, Wu \textit{et al.}~\cite{wu2025bridging} (CVPR\textquotesingle25), our method improves the average Top-1 and Top-5 accuracy by \textbf{3.7} and \textbf{3.9} percentage points, respectively. The gains over Song \textit{et al.}~\cite{song2024decoding} and Shi \textit{et al.}~\cite{shi2025brainalign} are even more pronounced, indicating that the proposed hierarchical alignment and spatiotemporal modeling strategy can also benefit MEG-based visual decoding.

In the subject-independent setting, the performance of all methods drops substantially, reflecting the difficulty of cross-subject generalization on MEG signals. Nevertheless, our method achieves the best average Top-1 accuracy of \textbf{2.3\%}, slightly outperforming Wu \textit{et al.}~\cite{wu2025bridging}. For Top-5 accuracy, our method obtains \textbf{8.6\%}, which is lower than Wu \textit{et al.} but remains competitive given the challenging subject-independent scenario. These results suggest that the proposed framework has good modality-level generality and can be extended from EEG to MEG signals, while also indicating that robust cross-subject MEG decoding remains a challenging problem requiring further subject-invariant representation learning.

\subsection{Ablation Study}

\begin{table*}
    \centering
    \caption{Subject-dependent ablation study of Top-1 and Top-5 accuracy (\%) in 200-way zero-shot classification.}
    \label{tab:sub-dependent-ab}
    \setlength{\tabcolsep}{4pt}
    \renewcommand{\arraystretch}{1.1}
    \resizebox{\textwidth}{!}
    {%
        \begin{tabular}{llccccccccccc}
            \toprule
            \textbf{Metrics} & \textbf{Methods} 
            & \textbf{Sub01} & \textbf{Sub02} & \textbf{Sub03} & \textbf{Sub04} & \textbf{Sub05} 
            & \textbf{Sub06} & \textbf{Sub07} & \textbf{Sub08} & \textbf{Sub09} & \textbf{Sub10} & \textbf{Avg.}\\
            \midrule

            \multirow{5}{*}{\makecell{Top-1\\Accuracy}}
            & Ours (All) 
            & \textbf{52.0} & \textbf{57.5} & \textbf{55.5} & \textbf{56.5} & \textbf{49.0} 
            & \textbf{57.5} & \textbf{55.0} & \textbf{66.0} & \textbf{54.5} & \textbf{63.0} & \textbf{56.7}\\
            & xTempAttn 
            & 39.0 & 29.5 & 26.5 & 34.0 & 21.0 & 36.0 & 31.5 & 52.5 & 32.5 & 51.0 & 35.4\\
            & xDGSTE 
            & 50.5 & 51.0 & 49.0 & 50.5 & 35.0 & 54.5 & 51.0 & \textbf{66.0} & 43.0 & 61.5 & 51.2\\
            & xEarlyStage 
            & 48.0 & 50.0 & 54.5 & 53.0 & 48.0 & 56.5 & 49.5 & 62.5 & 53.0 & 59.5 & 53.5\\
            & xLateStage 
            & 47.0 & 51.0 & 52.0 & 50.5 & 41.0 & 55.0 & 51.0 & 64.5 & 49.5 & 58.0 & 52.0\\
            \midrule
            \midrule

            \multirow{5}{*}{\makecell{Top-5\\Accuracy}}
            & Ours (All) 
            & 75.5 & 86.0 & \textbf{89.5} & \textbf{84.5} & 78.5 
            & \textbf{90.5} & \textbf{84.5} & \textbf{91.0} & \textbf{82.5} & 87.0 & \textbf{85.0}\\
            & xTempAttn 
            & 69.0 & 61.0 & 59.0 & 63.0 & 43.5 & 71.5 & 61.5 & 83.5 & 61.5 & 80.5 & 65.4\\
            & xDGSTE 
            & \textbf{82.0} & 86.5 & 82.5 & 82.0 & 72.0 & 87.0 & 80.5 & 90.0 & 77.0 & \textbf{89.0} & 82.9\\
            & xEarlyStage 
            & 76.5 & \textbf{87.0} & 87.0 & 81.5 & \textbf{79.5} & 87.5 & 83.5 & 89.5 & 81.0 & 86.0 & 83.9\\
            & xLateStage 
            & 74.5 & 84.0 & 86.5 & 82.5 & 79.0 & 83.5 & 80.5 & 88.0 & 81.5 & 85.0 & 82.5\\
            \bottomrule
        \end{tabular}%
    }
\end{table*}

\begin{table*}
    \centering
    \caption{Subject-independent ablation study of Top-1 and Top-5 accuracy (\%) in 200-way zero-shot classification.}
    \label{tab:sub-independent-ab}
    \setlength{\tabcolsep}{4pt}
    \renewcommand{\arraystretch}{1.1}
    \resizebox{\textwidth}{!}
    {%
        \begin{tabular}{llccccccccccc}
            \toprule
            \textbf{Metrics} & \textbf{Methods} 
            & \textbf{Sub01} & \textbf{Sub02} & \textbf{Sub03} & \textbf{Sub04} & \textbf{Sub05} 
            & \textbf{Sub06} & \textbf{Sub07} & \textbf{Sub08} & \textbf{Sub09} & \textbf{Sub10} & \textbf{Avg.}\\
            \midrule

            \multirow{5}{*}{\makecell{Top-1\\Accuracy}}
            & Ours (All) 
            & \textbf{14.0} & \textbf{16.5} & \textbf{8.5} & \textbf{15.0} & 11.0 
            & \textbf{14.0} & 12.0 & 12.0 & 12.5 & \textbf{19.0} & \textbf{13.5}\\
            & xTempAttn 
            & 6.5 & 16.0 & 4.0 & 10.5 & \textbf{13.0} & 6.5 & 3.0 & 11.5 & 13.0 & 13.5 & 9.8\\
            & xDGSTE 
            & 13.0 & 13.5 & 3.5 & \textbf{15.0} & 10.5 & 9.0 & \textbf{13.0} & \textbf{12.5} & 13.5 & 14.0 & 11.8\\
            & xEarlyStage 
            & 10.5 & \textbf{16.5} & 6.0 & \textbf{15.0} & 11.5 & 12.0 & 9.5 & 9.0 & 11.5 & 16.0 & 11.8\\
            & xLateStage 
            & 13.0 & 15.5 & \textbf{8.5} & 13.0 & 9.0 & 13.0 & 9.0 & 8.5 & \textbf{16.0} & 16.0 & 12.2\\
            \midrule
            \midrule

            \multirow{5}{*}{\makecell{Top-5\\Accuracy}}
            & Ours (All) 
            & \textbf{34.5} & \textbf{43.0} & \textbf{23.0} & 35.0 & \textbf{30.5} 
            & 32.5 & 29.0 & 31.5 & 33.0 & \textbf{44.5} & \textbf{33.7}\\
            & xTempAttn 
            & 19.0 & 34.5 & 18.5 & 28.0 & 27.5 & 27.0 & 14.5 & 33.5 & \textbf{42.5} & 31.5 & 27.7\\
            & xDGSTE 
            & 27.0 & 41.5 & 17.5 & \textbf{37.0} & 22.5 & 24.5 & \textbf{29.5} & \textbf{38.0} & 35.0 & 41.0 & 31.4\\
            & xEarlyStage 
            & 30.5 & 38.5 & 18.5 & 35.5 & 27.0 & \textbf{34.0} & 27.0 & 27.5 & 27.5 & 43.0 & 30.9\\
            & xLateStage 
            & 31.5 & \textbf{43.0} & 22.5 & 31.0 & 28.5 & 32.0 & 27.0 & 29.5 & 27.5 & 42.5 & 31.5\\
            \bottomrule
        \end{tabular}%
    }
\end{table*}

To evaluate the contribution of each component in the proposed framework, we conduct ablation studies under both intra-subject and inter-subject settings. The following variants are considered:
\begin{itemize}[itemsep=0pt, topsep=0pt]
    \item \textbf{Ours (All)}: The complete model with hierarchical embedding alignment, temporal attention, and DGSTE.
    \item \textbf{xTempAttn}: Removing the proposed temporal attention module.
    \item \textbf{xDGSTE}: Replacing the DGSTE module with an MLP encoder.
    \item \textbf{xEarlyStage}: Removing the early-stage branch.
    \item \textbf{xLateStage}: Removing the late-stage branch.
\end{itemize}

Table~\ref{tab:sub-dependent-ab} reports the subject-dependent ablation results. The complete model achieves the best average performance, with \textbf{56.7\%} Top-1 accuracy and \textbf{85.0\%} Top-5 accuracy. Removing the temporal attention module causes the most significant degradation, reducing Top-1 accuracy from \textbf{56.7\%} to \textbf{35.4\%} and Top-5 accuracy from \textbf{85.0\%} to \textbf{65.4\%}. This large drop demonstrates that temporal attention plays a crucial role in capturing stage-dependent neural dynamics during visual perception. Replacing DGSTE with an MLP also leads to a clear decline, with Top-1 accuracy decreasing to \textbf{51.2\%} and Top-5 accuracy decreasing to \textbf{82.9\%}. This indicates that explicitly modeling spatial electrode topology and temporal dependencies is more effective than using a simple flattened representation.

The effects of removing the early-stage and late-stage branches further verify the necessity of hierarchical modeling. Removing the early-stage branch reduces the average Top-1 accuracy to \textbf{53.5\%}, while removing the late-stage branch leads to a larger decrease to \textbf{52.0\%}. For Top-5 accuracy, the same trend is observed, with xEarlyStage and xLateStage obtaining \textbf{83.9\%} and \textbf{82.5\%}, respectively. These results suggest that both branches provide complementary information: the early-stage branch contributes low-level visual cues, whereas the late-stage branch captures higher-level semantic representations. The larger drop caused by removing the late-stage branch also suggests that semantic-level information is particularly important for zero-shot retrieval.

Table~\ref{tab:sub-independent-ab} presents the subject-independent ablation results. The complete model again achieves the best average Top-1 accuracy of \textbf{13.5\%} and the best average Top-5 accuracy of \textbf{33.7\%}, confirming its stronger cross-subject generalization. Removing temporal attention results in the largest performance drop, reducing Top-1 accuracy to \textbf{9.8\%} and Top-5 accuracy to \textbf{27.7\%}. This indicates that modeling temporal attention is not only beneficial for subject-dependent decoding, but also important for improving robustness across unseen subjects. Removing DGSTE, the early-stage branch, or the late-stage branch also consistently degrades performance, with average Top-1 accuracies of \textbf{11.8\%}, \textbf{11.8\%}, and \textbf{12.2\%}, respectively, and average Top-5 accuracies of \textbf{31.4\%}, \textbf{30.9\%}, and \textbf{31.5\%}, respectively.

Overall, the ablation results show that each component contributes positively to the proposed framework. Among them, temporal attention provides the most substantial improvement, demonstrating the importance of modeling stage-dependent EEG dynamics. DGSTE further enhances representation learning by exploiting structured spatiotemporal relationships, while the early-stage and late-stage branches jointly support hierarchical EEG-visual alignment. These findings validate the effectiveness of the proposed neuroscience-inspired design for both subject-dependent and subject-independent EEG visual decoding.

\begin{table*}
    \centering
    \caption{Effect of neighborhood size $K$ on Top-1 accuracy (\%) in 200-way zero-shot classification.}
    \label{tab:intra-sub-different-K}
    \setlength{\tabcolsep}{4pt}
    \renewcommand{\arraystretch}{1.1}
    \resizebox{\textwidth}{!}
    {%
        \begin{tabular}{llccccccccccc}
            \toprule
            \textbf{Metrics} & \textbf{Methods} 
            & \textbf{Sub01} & \textbf{Sub02} & \textbf{Sub03} & \textbf{Sub04} & \textbf{Sub05} 
            & \textbf{Sub06} & \textbf{Sub07} & \textbf{Sub08} & \textbf{Sub09} & \textbf{Sub10} & \textbf{Avg.}\\
            \midrule
            \multirow{5}{*}{\makecell{Top-1\\Accuracy}}
            & $K=1$ 
            & 48.0 & 56.5 & 53.5 & 53.5 & 45.0 & 55.5 & 49.0 & 63.5 & 52.5 & 60.0 & 53.7\\
            & $K=2$ 
            & 48.5 & 56.0 & \textbf{57.5} & 53.5 & \textbf{49.0} & 56.5 & 53.0 & 63.5 & 53.5 & 61.0 & 55.2\\
            & $K=4$ 
            & 49.0 & 54.5 & 54.0 & 56.0 & 48.0 & \textbf{59.0} & 52.0 & \textbf{66.0} & 50.5 & 61.0 & 55.0\\
            & $K=6$ 
            & \textbf{52.0} & \textbf{57.5} & 55.5 & \textbf{56.5} & \textbf{49.0} & 57.5 & \textbf{55.0} & \textbf{66.0} & \textbf{54.5} & 63.0 & \textbf{56.7}\\
            & $K=8$ 
            & 51.5 & 55.0 & 55.0 & 55.5 & \textbf{49.0} & 57.0 & 52.0 & 63.5 & 53.0 & \textbf{63.5} & 55.5\\
            \bottomrule
        \end{tabular}%
    }
\end{table*}
\subsection{Effect of Neighborhood Size $K$ in sCNet}
\label{sec:K-effect}
Since intra-subject trends are generally consistent with those observed under the inter-subject setting, and to reduce computational cost, this ablation is conducted only in the intra-subject scenario. 
We evaluate $K \in \{1, 2, 4, 6, 8\}$ under the intra-subject setting, with Top-1 accuracy results shown in Table~\ref{tab:intra-sub-different-K}.

These results suggest that a small \(K\) (e.g., \(K=1\)) produces an overly sparse graph that limits spatial information propagation, whereas a large \(K\) (e.g., \(K=8\)) may introduce redundant connections and cause over-smoothing or noise diffusion. Therefore, we choose \textbf{\(K=6\)} as a balanced default that better trades off connectivity and discriminability.

\begin{table}
\centering
\caption{Comparison of model complexity.}
\label{tab:model_complexity}
{
\setlength{\tabcolsep}{5pt}
\renewcommand{\arraystretch}{1.08}
\begin{tabular}{lccc}
\toprule[1pt]
\textbf{Methods} & \textbf{Parameters (M)} & \textbf{MMACs} & \textbf{MFLOPs} \\
\midrule[0.8pt]
Du \textit{et al.} \cite{du2023decoding}  & 2.7 & 1.4 & 2.7 \\
Song \textit{et al.} \cite{song2024decoding}  & 2.5 & 4.4 & 9.1 \\
Li \textit{et al.} \cite{li2024visual}  & 2.5 & 9.4 & 19.3 \\
Wei \textit{et al.} \cite{wei2024mb2c}  & 2.5 & 5.6 & 11.4 \\
Zhang \textit{et al.} \cite{zhang2025category} & 3.7 & 20.1 & 40.9 \\
Zhang \textit{et al.} \cite{zhang2025cognitioncapturer} & 13.5 & 54.0 & 108.8 \\
Wu \textit{et al.}~\cite{wu2025bridging} & 4.1 & 4.1 & 8.2 \\
Ours & 3.6 & 5.0 & 10.0 \\
\bottomrule[1pt]
\end{tabular}
}
\end{table}

\subsection{Model Complexity Comparison with Baseline Methods}
Table~\ref{tab:model_complexity} compares the model complexity of different methods in terms of parameter count, MACs, and FLOPs. Our approach achieves a favorable trade-off between performance and efficiency, requiring achieving superior decoding accuracy with a reasonable number of parameters and computational cost. This indicates that the proposed method delivers strong performance without requiring excessive model complexity, making it suited for practical EEG decoding applications.

\subsection{Discussion on Temporal Sensitivity}
Table~\ref{tab:tda_sensitivity} evaluates the sensitivity of ERP-STW to the Gaussian center and width parameters. The model achieves the highest accuracy with $(\mu_0,\sigma_0)=(25,15)$ for the early stage and $(\mu_1,\sigma_1)=(75,20)$ for the late stage, which is consistent with ERP-based EEG analyses in prior neuroscience studies~\cite{proverbio2007emergence,luck2011oxford,kappenman2021erp}.

\begin{table}
\centering
\caption{Sensitivity of $(\sigma,\mu)$ in ERP-STW by intra-subject 200-way zero-shot Top-1 accuracy.}
\label{tab:tda_sensitivity}
{
\setlength{\tabcolsep}{4pt}
\renewcommand{\arraystretch}{1.12}

\begin{minipage}[t]{0.48\linewidth}
\centering
\begin{tabular}{c|ccc}
\hline
\diagbox[height=1.8em, width=4em]{$\sigma_0$}{$\mu_0$} & 20 & 25 & 30 \\
\hline
10 & 56.0 & 55.6 & 56.2 \\
15 & 55.7 & 56.7 & 55.8 \\
20 & 55.5 & 55.0 & 56.0 \\
\hline
\end{tabular}
\end{minipage}
\hfill
\begin{minipage}[t]{0.48\linewidth}
\centering
\begin{tabular}{c|ccc}
\hline
\diagbox[height=1.8em, width=4em]{$\sigma_1$}{$\mu_1$} & 70 & 75 & 80 \\
\hline
10 & 56.0 & 54.9 & 53.9 \\
20 & 56.1 & 56.7 & 55.1 \\
30 & 56.6 & 56.0 & 54.8 \\
\hline
\end{tabular}
\end{minipage}
}
\end{table}

\section{Conclusion}
This work proposes a novel EEG-based visual decoding framework that incorporates hierarchical representation alignment, ERP-guided Stage-specific Temporal Weighting, and spatiotemporal structure modelling, effectively bridging the semantic gap between brain signals and visual stimuli. 
By explicitly aligning multi-level EEG representations with visual features and modelling temporal heterogeneity in neural responses, our method achieves state-of-the-art performance. Beyond performance gains, our approach introduces a neuroscience-inspired perspective to the field, offering a biologically grounded and interpretable decoding framework that advances the understanding of brain-visual correspondence in cognitive computing. This study offers a new perspective on brain decoding by bridging neuroscientific principles with deep learning design, and by modelling the hierarchical characteristics of visual cognition.

\printcredits

\section*{Data Availability Statement}
The datasets used in this study are publicly available. The THINGS-EEG dataset is available at \url{https://osf.io/3jk45/}, and the THINGS-MEG dataset is available at \url{https://openneuro.org/datasets/ds004212}. No new dataset was generated in this study.

\section*{Declaration of Competing Interest}
The authors declare that they have no known competing financial interests or personal relationships that could have appeared to influence the work reported in this paper.

\bibliographystyle{cas-model2-names}
\bibliography{Thispaper}

@inproceedings{singh2024learning,
  title={Learning robust deep visual representations from eeg brain recordings},
  author={Singh, P. and Dalal, D. and Vashishtha, G. and Miyapuram, K. and Raman, S.},
  booktitle={WACV},
  pages={7553--7562},
  year={2024}
}

@inproceedings{sugimoto2024image,
  title={Image generation using eeg data: A contrastive learning based approach},
  author={Sugimoto, Y. and Pongthanisorn, G. and Capi, G.},
  booktitle={IEEE CCECE},
  pages={794--798},
  year={2024}
}

@book{luck2011oxford,
  title={The Oxford handbook of event-related potential components},
  author={Luck, S. J. and Kappenman, E. S.},
  year={2011},
  publisher={Oxford university press}
}

@article{gifford2022large,
  title={A large and rich EEG dataset for modeling human visual object recognition},
  author={Gifford, A. T. and Dwivedi, K. and Roig, G. and Cichy, R. M.},
  journal={NeuroImage},
  volume={264},
  pages={119754},
  year={2022},
  publisher={Elsevier}
}

@software{ilharco_gabriel_2021_5143773,
  author       = {Ilharco, G. and others},
  title        = {OpenCLIP},
  month        = jul,
  year         = 2021,
  publisher    = {Zenodo},
  version      = {0.1},
  doi          = {10.5281/zenodo.5143773}
}

@article{felleman1991distributed,
  title={Distributed hierarchical processing in the primate cerebral cortex.},
  author={Felleman, D. J. and Van Essen, D. C.},
  journal={Cerebral cortex},
  volume={1},
  pages={1--47},
  year={1991}
}

@article{kappenman2021erp,
  title={ERP CORE: An open resource for human event-related potential research},
  author={Kappenman, E. S. and Farrens, J. L. and Zhang, W. and Stewart, A. X. and Luck, S. J.},
  journal={NeuroImage},
  volume={225},
  pages={117465},
  year={2021},
  publisher={Elsevier}
}

@article{xu2021review,
  title={Review of brain encoding and decoding mechanisms for EEG-based brain--computer interface},
  author={Xu, L. and Xu, M. and Jung, T. P. and Ming, D.},
  journal={Cognitive neurodynamics},
  volume={15},
  number={4},
  pages={569--584},
  year={2021},
  publisher={Springer}
}

@article{goodale1992separate,
  title={Separate visual pathways for perception and action},
  author={Goodale, M. A. and Milner, A. D.},
  journal={Trends in neurosciences},
  volume={15},
  number={1},
  pages={20--25},
  year={1992},
  publisher={Elsevier}
}

@article{graumann2022spatiotemporal,
  title={The spatiotemporal neural dynamics of object location representations in the human brain},
  author={Graumann, M. and Ciuffi, C. and Dwivedi, K. and Roig, G. and Cichy, R. M.},
  journal={Nature human behaviour},
  volume={6},
  pages={796--811},
  year={2022},
  publisher={Nature Publishing Group UK London}
}

@article{zeng2023dm,
  title={DM-RE2I: A framework based on diffusion model for the reconstruction from EEG to image},
  author={Zeng, H. and others},
  journal={Biomedical Signal Processing and Control},
  volume={86},
  pages={105125},
  year={2023},
  publisher={Elsevier}
}

@inproceedings{ferrante2024decoding,
  title={Decoding eeg signals of visual brain representations with a clip based knowledge distillation},
  author={Ferrante, M. and Boccato, T. and Bargione, S. and Toschi, N.},
  booktitle={ICLR Workshop},
  year={2024}
}

@inproceedings{ma2024cognition,
  title={Cognition-Supervised Saliency Detection: Contrasting EEG Signals and Visual Stimuli},
  author={Ma, J. and Ruotsalo, T.},
  booktitle={ACM MM},
  pages={7744--7753},
  year={2024}
}

@inproceedings{xiao2025eeg,
  title={EEG Decoding and Visual Reconstruction via 3D Geometric with Nonstationarity Modelling},
  author={Xiao, X. and Wei, K. and Zhong, J. and Wei, X. and Yan, J.},
  booktitle={ICASSP},
  pages={1--5},
  year={2025}
}

@article{bentin1996electrophysiological,
  title={Electrophysiological studies of face perception in humans},
  author={Bentin, S. and Allison, T. and Puce, A. and Perez, E. and McCarthy, G.},
  journal={Journal of cognitive neuroscience},
  volume={8},
  number={6},
  pages={551--565},
  year={1996},
  publisher={MIT Press One Rogers Street, Cambridge, MA 02142-1209, USA journals-info~…}
}

@article{thorpe1996speed,
  title={Speed of processing in the human visual system},
  author={Thorpe, S. and Fize, D. and Marlot, C.},
  journal={Nature},
  volume={381},
  number={6582},
  pages={520--522},
  year={1996},
  publisher={Nature Publishing Group UK London}
}

@article{akyurek2025temporal,
  title={Temporal integration as an adaptive process in visual perception, attention, and working memory},
  author={Akyürek, E. G.},
  journal={Neuroscience \& Biobehavioral Reviews},
  pages={106041},
  year={2025},
  publisher={Elsevier}
}

@article{du2023decoding,
  title={Decoding visual neural representations by multimodal learning of brain-visual-linguistic features},
  author={Du, C. and Fu, K. and Li, J. and He, H. },
  journal={IEEE TPAMI},
  volume={45},
  number={9},
  pages={10760--10777},
  year={2023},
  publisher={IEEE}
}

@inproceedings{song2024decoding,
  title={Decoding Natural Images from EEG for Object Recognition},
  author={Song, Y. and others},
  booktitle={ICLR},
  year={2024}
}

@article{li2024visual,
  title={Visual Decoding and Reconstruction via EEG Embeddings with Guided Diffusion},
  author={Li, D. and others},
  journal={NeurIPS},
  volume={37},
  pages={102822--102864},
  year={2024}
}

@article{chen2024visual,
  title={Visual neural decoding via improved visual-EEG semantic consistency},
  author={Chen, H. and He, L. and Liu, Y. and Yang, L.},
  journal={arXiv:2408.06788},
  year={2024}
}

@inproceedings{zhang2025category,
  title={Category-aware EEG image generation based on wavelet transform and contrast semantic loss},
  author={Zhang, E. and Zhang, Z. and Hanakawa, T.},
  booktitle={IJCAI},
  year={2025}
}

@inproceedings{zhang2025cognitioncapturer,
  title={CognitionCapturer: Decoding Visual Stimuli From Human EEG Signal With Multimodal Information},
  author={Zhang, K. and others},
  booktitle={AAAI},
  volume={39},
  number={13},
  pages={14486--14493},
  year={2025}
}

@inproceedings{wu2025bridging,
  title={Bridging the Vision-Brain Gap with an Uncertainty-Aware Blur Prior},
  author={Wu, H. and Li, Q. and Zhang, C. and He, Z. and Ying, X.},
  booktitle={CVPR},
  pages={2246--2257},
  year={2025}
}

@article{haynes2009decoding,
  title={Decoding visual consciousness from human brain signals},
  author={Haynes, J. D.},
  journal={Trends in cognitive sciences},
  volume={13},
  number={5},
  pages={194--202},
  year={2009},
  publisher={Elsevier}
}

@inproceedings{wei2024mb2c,
  title={Mb2c: Multimodal bidirectional cycle consistency for learning robust visual neural representations},
  author={Wei, Y. and Cao, L. and Li, H. and Dong, Y.},
  booktitle={ACM MM},
  pages={8992--9000},
  year={2024}
}

@article{proverbio2007emergence,
  title={The emergence of semantic categorization in early visual processing: ERP indices of animal vs. artifact recognition},
  author={Proverbio, A. M. and Del Zotto, M. and Zani, A.},
  journal={BMC neuroscience},
  volume={8},
  number={1},
  pages={24},
  year={2007},
  publisher={Springer}
}

@inproceedings{shi2025brainalign,
  title={BrainAlign: EEG-Vision Alignment via Frequency-Aware Temporal Encoder and Differentiable Cluster Assigner},
  author={Shi, E. and others},
  booktitle={MICCAI},
  pages={98--108},
  year={2025},
  organization={Springer}
}

@article{defferrard2016convolutional,
  title={Convolutional neural networks on graphs with fast localized spectral filtering},
  author={Defferrard, M. and Bresson, X. and Vandergheynst, P.},
  journal={NeurIPS},
  volume={29},
  year={2016}
}

@article{gramfort2013meg,
  title={MEG and EEG data analysis with MNE-Python},
  author={Gramfort, A. and others},
  journal={Frontiers in Neuroinformatics},
  volume={7},
  pages={267},
  year={2013},
  publisher={Frontiers Media SA}
}

@article{hebart2023things,
  title={THINGS-data, a multimodal collection of large-scale datasets for investigating object representations in human brain and behavior},
  author={Hebart, Martin N and Contier, Oliver and Teichmann, Lina and Rockter, Adam H and Zheng, Charles Y and Kidder, Alexis and Corriveau, Anna and Vaziri-Pashkam, Maryam and Baker, Chris I},
  journal={Elife},
  volume={12},
  pages={e82580},
  year={2023},
  publisher={eLife Sciences Publications, Ltd}
}

@article{carlson2013representational,
  title={Representational dynamics of object vision: the first 1000 ms},
  author={Carlson, Thomas and Tovar, David A and Alink, Arjen and Kriegeskorte, Nikolaus},
  journal={Journal of vision},
  volume={13},
  number={10},
  pages={1--1},
  year={2013},
  publisher={The Association for Research in Vision and Ophthalmology}
}

@article{cichy2014resolving,
  title={Resolving human object recognition in space and time},
  author={Cichy, Radoslaw Martin and Pantazis, Dimitrios and Oliva, Aude},
  journal={Nature neuroscience},
  volume={17},
  number={3},
  pages={455--462},
  year={2014},
  publisher={Nature Publishing Group US New York}
}

@article{cichy2016comparison,
  title={Comparison of deep neural networks to spatio-temporal cortical dynamics of human visual object recognition reveals hierarchical correspondence},
  author={Cichy, Radoslaw Martin and Khosla, Aditya and Pantazis, Dimitrios and Torralba, Antonio and Oliva, Aude},
  journal={Scientific reports},
  volume={6},
  number={1},
  pages={27755},
  year={2016},
  publisher={Nature Publishing Group UK London}
}

@article{yamins2016using,
  title={Using goal-driven deep learning models to understand sensory cortex},
  author={Yamins, Daniel LK and DiCarlo, James J},
  journal={Nature neuroscience},
  volume={19},
  number={3},
  pages={356--365},
  year={2016},
  publisher={Nature Publishing Group}
}

\end{document}